\documentclass[letterpaper]{article}
\usepackage{aaai2027}
\usepackage[hyphens]{url}
\usepackage{graphicx}
\usepackage{natbib}
\usepackage{caption}
\usepackage{booktabs}
\usepackage{multirow}
\usepackage{amsmath}
\usepackage{amssymb}
\title{CrowdSPH: A Learnable Weakly Compressible SPH Model for Dense Crowd Simulation}
\author{Tengfeng Lin\textsuperscript{\rm 1}, Chuanbo Hua\textsuperscript{\rm 1}, Lurong Xu\textsuperscript{\rm 2},\\
        Seunghee Park\textsuperscript{\rm 3}, Majid Sarvi\textsuperscript{\rm 4}, Inhi Kim\textsuperscript{\rm 1}\corresponding}
\affiliations{\textsuperscript{\rm 1}Korea Advanced Institute of Science and Technology\\
              \textsuperscript{\rm 2}Monash University, \textsuperscript{\rm 3}Sungkyunkwan University\\
              \textsuperscript{\rm 4}The University of Melbourne\\
              \{tengfenglin, inhi.kim\}@kaist.ac.kr}

\newcommand{\ours}{CrowdSPH}
\begin{document}

\maketitle

\begin{abstract}
Crowd simulation is crucial for evacuation planning and public safety management.
Existing learned methods built on the social force model assume that crowd motion is generated by individual-level responses to neighbors.
However, as density rises, pedestrian motion becomes increasingly governed by collective mechanics, which breaks this assumption, especially in dense evacuation scenarios.
Yet existing crowd models based on smoothed particle hydrodynamics (SPH) keep density estimation and the equation of state hand-crafted.
We propose \ours{}, a learned crowd simulation model built on weakly compressible SPH, leveraging its stability at high densities.
\ours{} is the first learnable weakly compressible SPH model for dense crowd simulation.
It retains the weakly compressible SPH force structure while learning density and the equation of state from real per-agent trajectories.
Experiments on the J\"ulich dense crowd evacuation datasets demonstrate that
\ours{} achieves state-of-the-art trajectory accuracy and net-flow validity.
Zero-shot experiments show its robust transferability across previously unseen corridor widths.
Ablations identify weakly compressible SPH as the most effective scaffold among the architectures evaluated.
We therefore recommend that future models of collective motion in dense crowds use weakly compressible SPH as a physical scaffold and learn the density estimator and equation of state from observed pedestrian trajectories.
\end{abstract}

\begin{links}
  \let\printedurl\url
  \renewcommand{\url}[1]{\leavevmode\pdfstartlink attr{/Border [0 0 0] /F 4} user{/Subtype /Link /A << /S /URI /URI (#1) >>}\printedurl{#1}\pdfendlink}
  \link{Code}{https://github.com/cifang-Kasit/CrowdSPH}

\end{links}

\section{Introduction}
\label{sec:introduction}

Crowd simulation is crucial for evacuation planning and public safety management~\citep{moussaid2011simple,haghani2024flow}.
Starting from an initial crowd state, it requires advancing every pedestrian in closed loop over a long horizon~\citep{chen2024spdiff}.
Each pedestrian is updated from previously simulated states, so each step reshapes the interactions of the next~\citep{liang2024vid}.
Small errors therefore accumulate over long rollouts, making it challenging to sustain both trajectory accuracy and physically plausible interactions~\citep{liu2026stddn}.

\begin{figure}[t]
\centering
\includegraphics[width=\columnwidth]{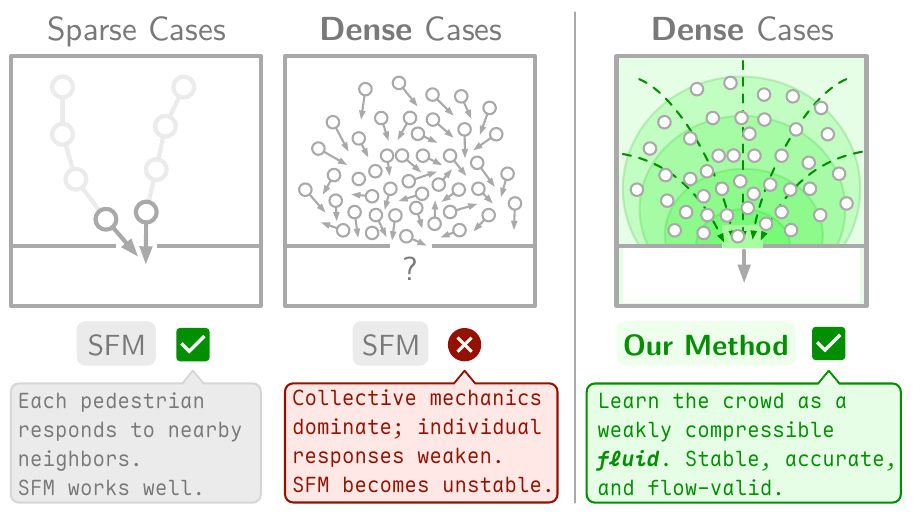}
\caption{Motivation for \ours{} in dense crowds.}
\label{fig:motivation}
\end{figure}

Crowd simulation has progressed from hand-crafted physical rules toward learned physical models.
Classical approaches model pedestrians through hand-crafted rules, most notably the Social Force Model (SFM)~\citep{helbing1995social}, which represents crowd motion as a sum of goal-driving and interaction forces.
Learned crowd simulation models extend the social-force scaffold with neural components,
environmental context, and macroscopic dynamics, improving trajectory accuracy
over hand-crafted models~\citep{chen2024spdiff,zhao2026envsocial,liu2026stddn,korbmacher2024comparison}.

These simulation models inherit the social-force assumption that motion is generated by each pedestrian's own response to neighbors, whether as distance-based repulsion~\citep{helbing1995social} or as anticipated avoidance~\citep{moussaid2011simple}.
However, as density rises, pedestrian motion becomes increasingly governed by collective mechanics~\citep{helbing2000simulating,nicolas2019mechanical}, which breaks this assumption, especially in dense evacuation scenarios.
Empirical analyses confirm this shift: pedestrian interactions are organized by anticipated collisions at low density but become dominated by direct physical contact at high density~\citep{cordes2024dimensionless,jin2019transition,rzezonka2022attempt}.

Dense crowds, with local densities above roughly $5$\,persons/m$^2$ where physical contact becomes unavoidable~\citep{jin2019transition}, exhibit fluid-like collective motion.
Smoothed particle hydrodynamics (SPH) brings this view to the particle level,
where trajectory data exist and local crowd density determines
pressure~\citep{yuan2020macroscopic}.
At high densities, social-force-based models become unstable, while SPH has been shown to keep dense crowd simulation stable~\citep{vantoll2020sph,vantoll2021extreme}.

Recent advances in differentiable and neural SPH make physics-guided learning
practical~\citep{toshev2024jaxsph,toshev2024neuralsph,winchenbach2026diffsph}.
Meanwhile, hand-crafted crowd SPH models have converged on treating dense crowds as weakly compressible flows~\citep{vantoll2020sph,vantoll2021extreme}.
In weakly compressible SPH, an equation of state sets each pedestrian's pressure based on the deviation of the local density from the rest density: pedestrians are pushed apart when the crowd compresses and drawn back when it expands, with the repulsive response far more sensitive to density than the attractive one.
However, no crowd simulation model has jointly learned density and the equation of state within this weakly compressible scaffold from real per-agent trajectories.

To fill this gap, we propose \ours{}, a learned crowd simulation model built on the constitutive principle of weakly compressible SPH.
It retains goal driving, pressure, and wall repulsion as a fixed force structure.
Within that structure, the pressure pathway learns density and the equation of state from real per-agent trajectories.
To preserve physical consistency during learning, we design the equation of state so that pressure increases monotonically with density, is zero at rest density, and responds asymmetrically to compression and expansion.
Experiments on three J\"ulich dense crowd evacuation datasets demonstrate that \ours{} attains the best trajectory accuracy among state-of-the-art crowd simulation models while achieving the highest net-flow validity.

Our contributions are summarized as follows:
\begin{itemize}
    \item We propose \ours{}, the first learnable weakly compressible SPH model for dense crowd simulation.
    Within a fixed force structure, it learns density and the equation of state from real per-agent trajectories. It attains the best trajectory accuracy and net-flow validity across three dense crowd evacuation datasets.
    \item We show \ours{}'s robust transferability through zero-shot experiments across previously unseen corridor widths.
    \item Our ablation studies show that learning density and the equation of state within weakly compressible SPH outperforms the fully analytic and less structured learned alternatives.

\end{itemize}
\section{Related Work}
\label{sec:related}

\subsection{Learned Crowd Simulation}
\begin{table*}[t]
\centering
\small
\setlength{\tabcolsep}{4pt}
\begin{tabular*}{\textwidth}{@{\extracolsep{\fill}}lccccc@{}}
\toprule
Model & Learned & A.R. & Guidance & Dense & N.F. \\
\midrule
SFM~\citep{helbing1995social} & $\times$ & $\checkmark$ & SFM & $\times$ & $\times$ \\
GCFM~\citep{chraibi2010generalized} & $\times$ & $\checkmark$ & SFM & $\times$ & $\checkmark$ \\
GCVM~\citep{xu2019generalized} & $\times$ & $\checkmark$ & Velocity & $\times$ & $\checkmark$ \\
SPDiff~\citep{chen2024spdiff} & $\checkmark$ & $\checkmark$ & SFM & $\times$ & $\times$ \\
STDDN~\citep{liu2026stddn} & $\checkmark$ & $\checkmark$ & SFM, Macro. & $\times$ & $\times$ \\
CrowdEGL~\citep{liu2024crowdegl} & $\checkmark$ & $\times$ & -- & $\checkmark$ & $\times$ \\
IVID~\citep{liang2024vid,liang2026ivid} & $\checkmark$ & $\checkmark$ & -- & $\times$ & $\times$ \\
FusionForceNet~\citep{dusek2026direct} & $\checkmark$ & $\checkmark$ & SFM & $\checkmark$ & $\times$ \\
\textbf{\ours{} (proposed)} & $\checkmark$ & $\checkmark$ & \textbf{WCSPH} & $\checkmark$ & $\checkmark$ \\
\bottomrule
\end{tabular*}
\caption{Comparison of crowd simulation models as originally evaluated. Learned: includes a neural network trained on data; A.R.: autoregressive rollout for long-term simulation; Guidance: the physical structure guiding the model; Dense: validated in the dense regime beyond $5$\,persons/m$^2$; N.F.: evaluation includes net flow; Macro.: macroscopic dynamics.}
\label{tab:rw_comparison}
\end{table*}
Microscopic crowd modeling began with the social force model \citep{helbing1995social,helbing2000simulating} and matured through calibrated force- and velocity-based variants \citep{chraibi2010generalized,xu2019generalized}.
Deep learning has since been integrated into the social force structure: PCS replaces its interaction term with graph neural networks \citep{zhang2022physics}, NSP uses neural networks to estimate the velocity relaxation time and the strength of repulsion between pedestrians \citep{yue2022nsp}, SPDiff couples the social-force decomposition with a diffusion model \citep{chen2024spdiff}, STDDN adds macroscopic continuity regularization \citep{liu2026stddn}, and SA-PINN enforces physical admissibility during training \citep{tan2025sapinn}.
These models remain reliable at low to moderate densities; SA-PINN, for instance, is validated only up to $3$\,persons/m$^2$.
To model pedestrian dynamics at higher densities, most studies draw on trajectories recorded in the J\"ulich experiments. For example, \citet{tordeux2019prediction} used these trajectories to train neural networks to predict pedestrian speeds. Temporal convolutional networks learn next-step velocities in closed loop \citep{liang2024vid,liang2026ivid}, equivariant graph networks learn dense single-scene dynamics \citep{liu2024crowdegl}, and neural networks learn the forces of an SFM-based model \citep{dusek2026direct}.
Still, physics-guided deep learning approaches for dense crowd modeling typically build on the social force model, which primarily describes pedestrian interactions at low to moderate densities.
Table~\ref{tab:rw_comparison} summarizes these models.

\subsection{SPH Models of Dense Crowds}
For dense crowds, fluid analogies offer a natural way to describe collective motion. \citet{yuan2020macroscopic} used SPH to model crowd flow as a continuum.
Optical flow from video provides observations of collective motion at this scale. \citet{zhou2024hinn} used these observations to model crowd velocity fields, while \citet{he2025crowd} used them to fit a crowd stress model based on the mechanics of weakly compressible fluids.

At the individual level, agent-based models use \emph{weakly compressible} SPH to compute pressure forces between pedestrians \citep{vantoll2020sph,vantoll2021extreme}. These models prescribe a linear equation of state relating density to pressure and allow each pedestrian's rest density to change over time.

The weakly compressible formulation and its tensile instability are classical \citep{monaghan1994simulating,becker2007weakly,swegle1995smoothed,monaghan2000sph}. Recent work on particle simulation includes differentiable SPH solvers \citep{winchenbach2026diffsph,toshev2024jaxsph}, hybrid neural--SPH corrections and emulators \citep{toshev2024neuralsph,amato2024sph}, and graph-network simulators \citep{sanchezgonzalez2020learning}. Incorporating physical structure into learned models can improve generalization \citep{woodward2023physics,prantl2022guaranteed,ling2016reynolds}.
An open question is whether an agent-based SPH crowd model can learn its equation of state from individual pedestrian trajectories.

\subsection{Evaluation Metrics for Crowd Simulation}
Recent studies show that low distance-based trajectory errors do not guarantee realistic pedestrian behavior \citep{korbmacher2022review,korbmacher2024comparison,weng2023joint}.
Research on controlled bottleneck experiments has shown that, for evacuation, a crowd simulation model must also be evaluated on the net-flow it produces \citep{seyfried2009new,steffen2010methods,haghani2019crowd}.
A full-spectrum sensitivity analysis across all model layers found that simulated evacuation time depends, by far, most on the parameters that determine the discharge rate at bottlenecks; a model that fails to reproduce bottleneck flows renders refinement of every other layer in vain \citep{haghani2024flow}.
Learned crowd simulation models, however, are still trained and selected almost exclusively on trajectory error.

\ours{} addresses these gaps by learning density and the equation of state
inside the weakly compressible SPH scaffold from real per-agent trajectories
and evaluating closed-loop simulations at both trajectory and net-flow levels.
\section{Preliminaries}
\label{sec:prelim}

\subsection{Problem Formulation}
\label{sec:method:setup}

We study goal-conditioned, closed-loop simulation of dense crowds moving
through a bottleneck.
For a group of $N$ pedestrians, we denote the crowd state at time step $t$
by $\mathcal{Q}^{t}=(\mathbf{X}^{\leq t},\mathbf{V}^{\leq t},\mathbf{g})$,
where $\mathbf{X}^{\leq t}$ and $\mathbf{V}^{\leq t}$ denote the position and
velocity histories up to and including step $t$, and $\mathbf{g}$ is the shared
destination.
The $i$th rows of $\mathbf{X}^{t},\mathbf{V}^{t}\in\mathbb{R}^{N\times2}$
give pedestrian $i$'s position $\mathbf{x}_i^t$ and velocity
$\mathbf{v}_i^t$, respectively.
The scene geometry is a fixed set of wall segments~$\mathcal{E}$.

For fixed goal-driving parameters, the simulator $\mathcal{F}_\theta$ predicts the
per-pedestrian accelerations $\mathbf{A}^{t}\in\mathbb{R}^{N\times2}$, with
rows $\mathbf{a}_i^{t}$,
\begin{equation*}
\mathbf{A}^{t}=\mathcal{F}_{\theta}(\mathcal{Q}^{t},\mathcal{E}),
\end{equation*}
after which the update uses semi-implicit Euler integration with a
fixed step $\Delta t$,
\begin{equation*}
\mathbf{v}_i^{t+1}=\mathbf{v}_i^{t}+\mathbf{a}_i^{t}\,\Delta t,
\qquad
\mathbf{x}_i^{t+1}=\mathbf{x}_i^{t}+\mathbf{v}_i^{t+1}\,\Delta t .
\end{equation*}
After initialization, each step uses the simulated positions and velocities.

\subsection{Force Decomposition}
\label{sec:prelim:forces}

Following agent-based SPH crowd models, we decompose each pedestrian's
acceleration into three forces per unit mass,
\begin{equation}
\mathbf{a}_i^{t} =
\mathbf{F}^{\mathrm{dest}}_i+
\mathbf{F}^{P}_i+
\mathbf{F}^{\mathrm{wall}}_i ,
\label{eq:dynamics}
\end{equation}
where $\mathbf F_i^{\mathrm{dest}}$ and $\mathbf F_i^{\mathrm{wall}}$ are
the analytic goal-driving and wall-repulsion terms~\citep{helbing1995social,greenshields1935study},
and $\mathbf F_i^P$ models inter-pedestrian interaction through WCSPH pressure
(Section~\ref{sec:prelim:wcsph})~\citep{vantoll2021extreme}.
The goal-driving term uses a desired speed $v_{0,i}$ estimated from pedestrian $i$'s historical trajectory data for the same run.

\subsection{Weakly Compressible SPH}
\label{sec:prelim:wcsph}

SPH represents each pedestrian as a particle of mass $m$ and estimates the
local density by kernel summation over $\mathcal{N}_i$, the set of other
pedestrians within radius $h$ of $i$,
\begin{equation}
\rho_i = m\sum_{j\in\mathcal{N}_i} W(q_{ij}) + m\,W(0),
\qquad q_{ij}=r_{ij}/h,
\label{eq:sph-density}
\end{equation}
where $W$ is a nonnegative, radially decreasing, compactly supported,
unit-normalized kernel with smoothing length $h$, $r_{ij}$ is the pair
distance, and the second term is the particle's own contribution.
With rest density $\rho_0$, stiffness $c$, and exponent $\gamma$, the weakly
compressible constitutive model maps density to pressure through the Tait
equation of state~\citep{monaghan1994simulating,becker2007weakly},
\begin{equation}
\begin{aligned}
p_T(\rho)&=\frac{c^2\rho_0}{\gamma}
\left[\left(\frac{\rho}{\rho_0}\right)^{\gamma}-1\right],\\
p'_T(\rho)&=c^2\left(\frac{\rho}{\rho_0}\right)^{\gamma-1}>0\quad(\rho>0).
\end{aligned}
\label{eq:tait}
\end{equation}
The rest-density anchor $p_T(\rho_0)=0$ and positive slope make the pressure
repel compressed neighborhoods and draw expanded ones toward $\rho_0$, while
a large $c$ keeps density deviations small and the flow weakly compressible.
Under negative pressure, the standard symmetric SPH operator induces a uniform
attractive mode that can clump particles, a failure known as tensile
instability~\citep{swegle1995smoothed,monaghan2000sph}.

\section{\ours{}: the Proposed Method}
\label{sec:method}

\begin{figure*}[t]
\centering
\includegraphics[width=0.85\textwidth]{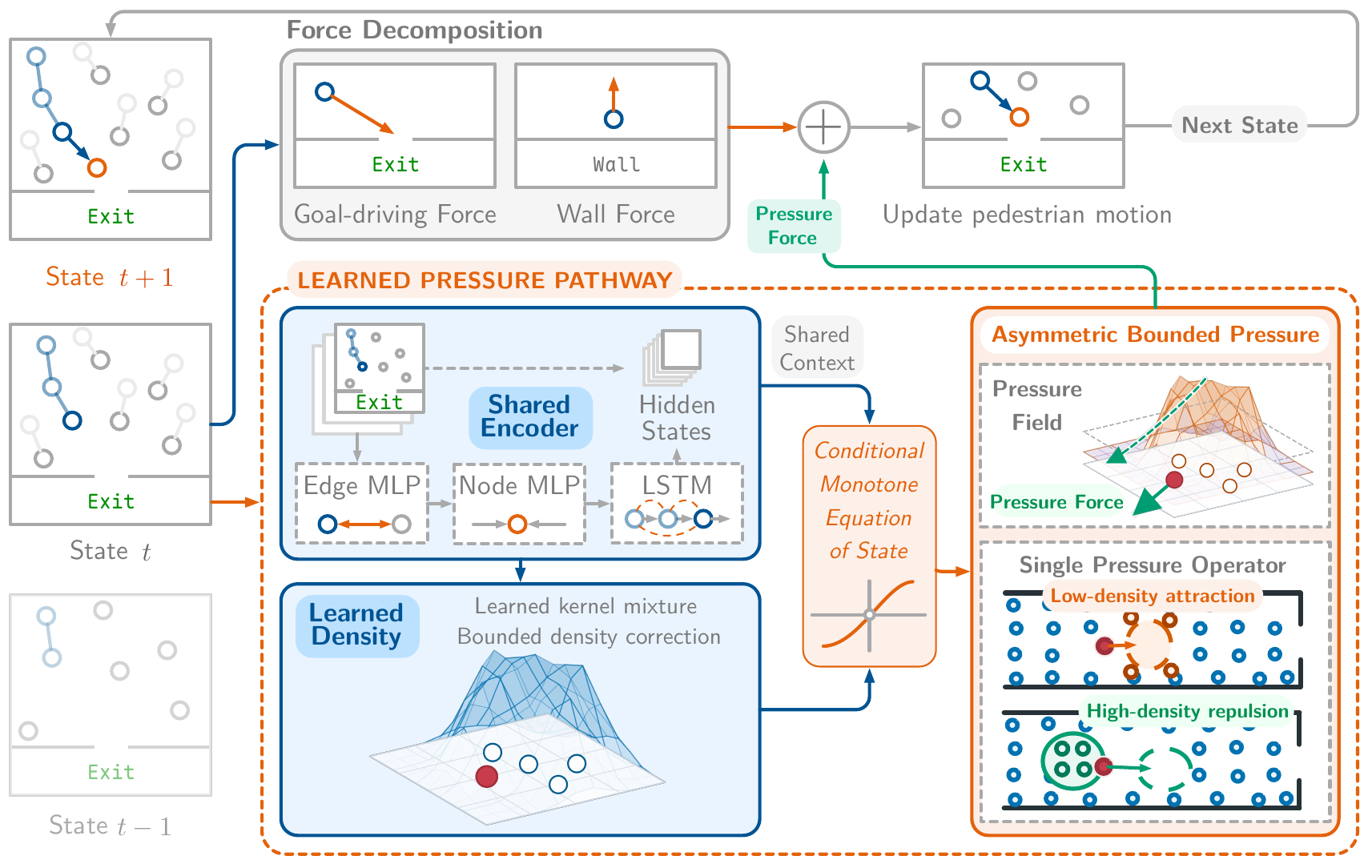}
\caption{Overview of the \ours{} simulation framework.}
\label{fig:framework}
\end{figure*}

\ours{} keeps the force structure of Eq.~\eqref{eq:dynamics} fixed and learns
density and the equation of state within the pressure pathway
(Figure~\ref{fig:framework}).
There is no unconstrained residual-force output.

\subsection{Shared Spatio-Temporal Encoder}
\label{sec:method:shared}

\paragraph{Inputs and neighborhood.}
Every $\kappa$ simulator steps, the encoder reads the directed
$K$-nearest-neighbor graph, while density and pressure forces use all
neighbors within radius $h$.
Each history frame $s=1,\ldots,H$ provides a node vector
$\mathbf{y}_i^s$ covering the agent's own state together with its goal and
boundary context, and an edge vector $\mathbf{d}_{ij}^s$ of
relative position and motion for each of the $K$ neighbor slots,
with valid neighbors indexed by $\mathcal K_i^s$.

\paragraph{Shared encoder.}
An edge MLP $g_\theta$ embeds every valid edge, the masked mean of these
embeddings is concatenated with the node vector, a node MLP $h_\theta$ turns
the pair into a per-frame representation, and a one-layer LSTM aggregates the
$H$-frame history into the shared latent $\mathbf{z}_i^t$,
\begin{equation*}
\begin{aligned}
\bar{\mathbf{d}}_i^s&=\frac{1}{\lvert\mathcal K_i^s\rvert}
\sum_{j\in\mathcal K_i^s}g_\theta\bigl(\mathbf{d}_{ij}^s\bigr),\\
\mathbf{z}_i^t&=\operatorname{LSTM}\Bigl(
\bigl\{h_\theta\bigl(\mathbf{y}_i^s,\bar{\mathbf{d}}_i^s\bigr)
\bigr\}_{s=1}^{H}\Bigr).
\end{aligned}
\end{equation*}
Sharing $\mathbf{z}_i^t$ avoids training three encoders and reduces
net-flow error in the ablation (Table~\ref{tab:ablation}).
All three learned heads read this same $\mathbf{z}_i^t$: the kernel mixture weights
$\boldsymbol{\mu}_i$ entering Eq.~\eqref{eq:khead}, the density correction
$\delta_i$ of Eq.~\eqref{eq:rhead}, and the pressure-slope multiplier
$\omega_\theta$ of Eq.~\eqref{eq:multiplier}, each introduced below with the
constitutive term it parameterizes.

\subsection{Learned Density}
\label{sec:method:kr}

\paragraph{Learned kernel mixture.}
The kernel network maps $\mathbf{z}_i^t$ to six logits and applies a softmax,
$\boldsymbol{\mu}_i=\operatorname{softmax}(\mathbf{W}_K\mathbf{z}_i^t+
\mathbf{b}_K)$.
The first basis is the two-dimensional Wendland $C^4$ kernel,
\begin{equation*}
\phi_0(q)=\frac{9}{\pi h^2}(1-q)_+^6
\left(1+6q+\frac{35}{3}q^2\right),
\end{equation*}
and the other five bases are
$\phi_{a-1}(q)=\frac{(a+1)(a+2)}{2\pi h^2}(1-q)_+^a$ for
$a\in\{2,3,4,5,6\}$, where $(x)_+=\max(x,0)$. All six normalization constants are fixed by unit
integration in two dimensions, and the smoothing length $h$ is common to
every basis.
Every basis satisfies the kernel conditions of
Eq.~\eqref{eq:sph-density}, so their convex mixture is also a valid SPH
kernel.
For a pair $(i,j)$, we symmetrize the mixture before evaluating the kernel,
\begin{equation}
\boldsymbol{\mu}_{ij}=\tfrac12(\boldsymbol{\mu}_i+\boldsymbol{\mu}_j),
\qquad
W_{ij}^{\theta}=\sum_{b=0}^{5}\mu_{ij,b}\phi_b(q_{ij}),
\label{eq:khead}
\end{equation}
so that $W_{ij}^{\theta}=W_{ji}^{\theta}$. The pressure operator
in Eq.~\eqref{eq:antuono} uses
$\nabla_i W_{ij}^{\theta}=\sum_{b=0}^{5}\mu_{ij,b}\,\nabla_i\phi_b(q_{ij})$,
with the mixture weights held fixed, so exchanging $i$ and $j$ reverses
the kernel gradient.
\paragraph{Bounded density correction.}
Replacing the fixed kernel in Eq.~\eqref{eq:sph-density} with
$W_{ij}^{\theta}$ gives the kernel-based, self-inclusive density
\begin{equation*}
\rho_i^K =
m\sum_{j\in\mathcal{N}_i}W_{ij}^{\theta}
+m\sum_{b=0}^{5}\mu_{i,b}\phi_b(0) .
\end{equation*}
Pedestrians, however, are discrete, self-driven agents, not a
weakly compressible continuum, so the kernel density is a physics-informed
reference state.
The correction head therefore supplies a log-density calibration bounded by
$\rho_{\mathrm{cap}}$ for this pedestrian--WCSPH model mismatch,
\begin{equation}
\delta_i=\mathbf{W}_R\mathbf{z}_i^t+b_R,\qquad
\rho_i=\rho_i^K\exp\!\left(\rho_{\mathrm{cap}}\tanh\delta_i\right).
\label{eq:rhead}
\end{equation}
The heads learn weights $\mathbf W_K,\mathbf W_R$ and biases $\mathbf b_K,b_R$.
The correction multiplies the kernel density by a factor in
$[e^{-\rho_{\mathrm{cap}}},e^{\rho_{\mathrm{cap}}}]$, preserving positivity.

\subsection{Conditional Monotone Equation of State}
\label{sec:method:eos}

\paragraph{Learned pressure slope.}
We model the equation of state with a conditional unconstrained monotonic
neural network (UMNN)~\citep{wehenkel2019unconstrained}: an MLP
$f_\theta(u,\mathbf{z}_i^t)$, taking a density argument $u$ and the shared
context $\mathbf{z}_i^t$, predicts a log-scale correction to the Tait
pressure slope $p'_T$ of Eq.~\eqref{eq:tait}, with $s_{\mathrm{cap}}$
bounding the log correction in the multiplier
\begin{equation}
\omega_\theta(u,\mathbf{z}_i^t)=
\exp\!\left[\operatorname{clamp}\!\left(
f_\theta(u,\mathbf{z}_i^t),-s_{\mathrm{cap}},s_{\mathrm{cap}}
\right)\right] ,
\label{eq:multiplier}
\end{equation}
giving the raw pressure for $\rho_i$ in the integration range,
\begin{equation*}
p_{\mathrm{raw}}(\rho_i,\mathbf{z}_i^t)=
\int_{\rho_0}^{\rho_i}
p'_T(u)\,\omega_\theta(u,\mathbf{z}_i^t)\,\mathrm{d}u .
\end{equation*}
For fixed context $\mathbf{z}_i^t$,
\begin{equation*}
\frac{\partial p_{\mathrm{raw}}}{\partial\rho_i}
=p'_T(\rho_i)\,\omega_\theta(\rho_i,\mathbf{z}_i^t) > 0 ,
\end{equation*}
so the network learns a context-dependent positive \emph{multiplier of the
pressure slope}, and the integral produces pressure.

\paragraph{Bounded log-slope correction.}
The symmetric interval $[-s_{\mathrm{cap}},s_{\mathrm{cap}}]$ confines
$\omega_\theta$ to $[e^{-s_{\mathrm{cap}}},e^{s_{\mathrm{cap}}}]$, so the raw pressure
slope stays within a fixed factor of the analytic Tait slope on the
integration interval.
The integral vanishes at $\rho_0$, so
$p_{\mathrm{raw}}(\rho_0,\mathbf{z})=0$ for every context.

\paragraph{Asymmetric bounded pressure.}
We apply a sign-asymmetric saturation to the raw pressure,
\begin{equation*}
P_i =
\begin{cases}
P_+\tanh(p_{\mathrm{raw}}/P_+), & p_{\mathrm{raw}}\ge 0,\\[2pt]
\beta P_+\tanh(p_{\mathrm{raw}}/(\beta P_+)),
& p_{\mathrm{raw}}<0,
\end{cases}
\end{equation*}
where $P_+>0$ is the compressive cap and $0<\beta<1$ sets the
lower pressure limit $-\beta P_+$.

\subsection{Pressure Force}
\label{sec:method:force}

\paragraph{Signed pressure operator.}
We apply the tensile-instability switch of \citet{sun2018tic}, also
used by \citet{antuono2021les}, to every pedestrian's pressure force,
\begin{equation}
\widetilde{\mathbf{F}}^{P}_i =
-\sum_{j\in\mathcal{N}_i}
\frac{m\,[P_j+\sigma_iP_i]}{\rho_i\rho_j}\,
\nabla_iW_{ij}^{\theta},
\label{eq:antuono}
\end{equation}
where $\sigma_i=+1$ if $P_i\ge0$ and $\sigma_i=-1$ otherwise.
We use $\mathbf{F}^P_i=C(\widetilde{\mathbf{F}}^P_i)$, where $C$ caps
the Euclidean norm at $25\,\mathrm{m/s^2}$.
For negative $P_i$, the difference form suppresses the uniform tensile mode
that otherwise encourages clumping.
This effective pressure models pedestrians' responses to crowding and
allows nonreciprocal pair forces.

\subsection{Two-Stage Training}
\label{sec:method:training}

\ours{} is trained in two stages.
Stage one is a supervised warm-up: over single-step updates, the pressure
force is regressed toward the target acceleration after subtracting the
analytic destination and wall forces,
\begin{equation*}
\mathcal{L}_{\mathrm{warm}}=
\frac{1}{|\mathcal{B}|}\sum_{i\in\mathcal{B}}
\ell_1^{\mathrm{smooth}}\!\left(
\mathbf{F}^{P}_i,\;
C(\mathbf{a}_i^{\ast}
-\mathbf{F}^{\mathrm{dest}}_i
-\mathbf{F}^{\mathrm{wall}}_i)
\right),
\end{equation*}
where $\mathcal{B}$ is the batch of single-step samples,
$\mathbf{a}_i^{\ast}$ is the observed acceleration, and
$\ell_1^{\mathrm{smooth}}$ is the smooth-$\ell_1$ loss.
Stage two is closed-loop rollout training: the simulator is unrolled over
150-step windows with the recurrent graph detached every 25 steps, and the
objective combines the position error with the kernel-entropy regularizer
of Eq.~\eqref{eq:entropy},
\begin{equation*}
\mathcal{L}_{\mathrm{roll}}=
\frac{1}{|\mathcal{A}|}\sum_{(i,t)\in\mathcal{A}}
\left\lVert\hat{\mathbf{x}}_i^t-\mathbf{x}_i^t\right\rVert_2
+\mathcal{L}_{\mathrm{ent}} ,
\end{equation*}
where $\mathcal{A}$ is the set of valid agent--step pairs,
$\hat{\mathbf{x}}_i^t$ is the simulated position, and $\mathbf{x}_i^t$ the
observed one.
\paragraph{Kernel-entropy regularizer.}
Let $\mathcal{I}$ index active pedestrians at the last pressure update
in a training window, and let $\tilde{\mu}_{i,b}=\max(\mu_{i,b},10^{-12})$.
\begin{equation}
\begin{aligned}
\bar S&=-\frac{1}{|\mathcal{I}|}\sum_{i\in\mathcal{I}}\sum_{b=0}^{5}
\tilde{\mu}_{i,b}\log\tilde{\mu}_{i,b},\\
\mathcal{L}_{\mathrm{ent}}
&=\lambda_{\mathrm{ent}}\,[\max(0,\bar S_{\min}-\bar S)]^2 .
\end{aligned}
\label{eq:entropy}
\end{equation}
The weight $\lambda_{\mathrm{ent}}$ scales the penalty for mean entropy
below $\bar S_{\min}$, discouraging collapse onto one basis.
\section{Experiments}
\label{sec:experiments}

We evaluate trajectory accuracy and net-flow validity on three datasets, then test corridor-width transfer and ablate the learned components and WCSPH scaffold on CrowdQueue.

\begin{table*}[!t]
\centering
{%
\small
\setlength{\tabcolsep}{3.0pt}
\begin{tabular*}{\textwidth}{@{\extracolsep{\fill}}lc*{9}{c}@{}}
\toprule
 & & \multicolumn{3}{c}{CrowdQueue} &
 \multicolumn{3}{c}{Bottleneck-SG} &
 \multicolumn{3}{c}{Narrow-door} \\
\cmidrule(lr){3-5}\cmidrule(lr){6-8}\cmidrule(lr){9-11}
Method & Params (M) &
MAE\,$\downarrow$ & FCM\,$\downarrow$ & OT\,$\downarrow$ &
MAE\,$\downarrow$ & FCM\,$\downarrow$ & OT\,$\downarrow$ &
MAE\,$\downarrow$ & FCM\,$\downarrow$ & OT\,$\downarrow$ \\
\midrule
SFM                        & -- & 1.762 & 34.731 & 1.733 & 1.660 & 4.058 & 2.449 & 1.537 & 37.848 & 1.261 \\
GCVM                       & -- & 1.074 & 33.750 & \underline{1.590} & 1.124 & 10.668 & \underline{1.437} & \underline{0.729} & 35.333 & \underline{1.028} \\
GCFM                       & -- & \underline{0.942} & 29.818 & 2.469 & 0.858 & 12.555 & 1.997 & N/A & N/A & N/A \\
STDDN                      & 0.18 & 4.605 & 20.476 & 38.378 & 2.162 & 10.386 & 8.776 & 1.951 & 18.248 & 13.226 \\
CrowdEGL                   & 0.16 & 4.055 & 22.686 & 93.955 & 1.833 & 23.200 & 3.589 & 1.903 & 32.423 & 3.720 \\
SPDiff                     & 0.16 & 3.459 & 30.179 & 23.137 & 1.519 & 3.268 & 3.749 & 3.002 & 18.331 & 24.407 \\
IVID                       & 0.11 & 1.497 & 16.067 & 18.517 & 0.967 & \underline{2.728} & 2.102 & 1.559 & 38.347 & 4.529 \\
FusionForceNet             & 3.13 & 1.080 & \underline{5.481} & 18.816 & \underline{0.747} & 5.445 & 2.303 & 0.776 & \underline{8.216} & 1.609 \\
\midrule
\textbf{\ours{}}           & 0.08 & \textbf{0.704} & \textbf{1.097} & \textbf{0.525} & \textbf{0.703} & \textbf{2.568} & \textbf{0.462} & \textbf{0.690} & \textbf{4.949} & \textbf{0.738} \\
\bottomrule
\end{tabular*}
}
\caption{Closed-loop comparison of all methods on the three named
datasets.
\textbf{Bold} marks the best and \underline{underline} the second-best value of
each metric within each dataset.
}
\label{tab:baselines}
\end{table*}

\subsection{Experimental Setup}
\label{sec:exp_setup}

\paragraph{Datasets.}
The main comparisons use per-agent trajectories from three published
datasets hosted by the J\"ulich Pedestrian Dynamics Data Archive:
CrowdQueue~\cite{adrian2020crowds},
Bottleneck-SG~\cite{vonkruchten2017empirical}, and
Narrow-door~\cite{garcimartin2017pedestrian}.
Each dataset is restricted to its dense regime.
The train/validation/test splits comprise 2/1/1 runs for CrowdQueue, 4/1/1 for Bottleneck-SG, and 20/4/8 for Narrow-door.

\paragraph{Baselines.}
We compare against eight external simulators under the same evaluation setting.
The analytic group contains the social force model (SFM, JuPedSim
implementation)~\cite{helbing1995social}, the generalized collision-free
velocity model (GCVM)~\cite{xu2019generalized}, and the generalized
centrifugal-force model (GCFM)~\cite{chraibi2010generalized}; the learned
group contains STDDN~\cite{liu2026stddn}, CrowdEGL~\cite{liu2024crowdegl},
SPDiff~\cite{chen2024spdiff}, IVID~\cite{liang2026ivid}, and
FusionForceNet~\cite{dusek2026direct}.
CrowdEGL is natively a single-step predictor, so we roll it out through a
closed-loop adapter.
GCVM and IVID are disclosed partial reproductions; GCFM cannot be evaluated on
Narrow-door under the shared evaluation settings.

We select checkpoints by lowest validation MAE and report test results in Tables~\ref{tab:baselines}, \ref{tab:ablation}, and~\ref{tab:physical}.

\paragraph{Metrics.}
All methods are evaluated over the same window, which extends to the end of
each run.
\textbf{MAE} is the mean Euclidean position error in meters over valid
pedestrian--step pairs.
\emph{Net-flow} is the number of pedestrians that have crossed the exit line
up to a given time.
\textbf{FCM}, the flow curve mismatch, is the time-averaged absolute
difference between the simulated and the observed net-flow,
\begin{equation*}
\mathrm{FCM}=\frac{1}{T}\sum_{t=1}^{T}
\bigl\lvert\hat{\Phi}^{t}-\Phi^{t}\bigr\rvert ,
\end{equation*}
where $\Phi^{t}$ and $\hat{\Phi}^{t}$ are the observed and the simulated
net-flow at step $t$, and $T$ is the number of rollout steps.
\textbf{OT} is an entropically regularized optimal transport
distance~\cite{villani2021,cuturi2013}, measuring the
similarity between the simulated and observed position distributions.

\subsection{Overall Performance}
\label{sec:exp_main}
\begin{figure}[t]
\centering
\setlength{\tabcolsep}{0.4pt}
\begin{tabular}{@{}ccc@{}}
{\small\bfseries Ground Truth} &
{\small\bfseries \ours{}} &
{\small\bfseries FusionForceNet} \\
\multicolumn{3}{c}{\footnotesize\itshape CrowdQueue} \\
\includegraphics[width=0.325\columnwidth]{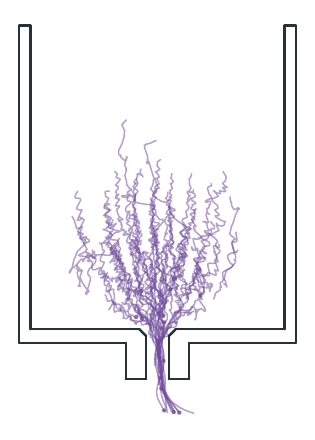} &
\includegraphics[width=0.325\columnwidth]{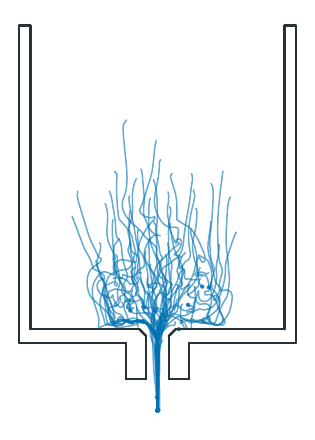} &
\includegraphics[width=0.325\columnwidth]{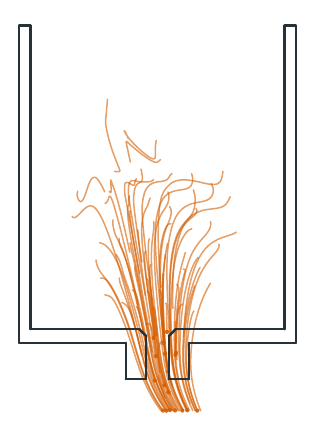} \\[0.2ex]
\multicolumn{3}{c}{\footnotesize\itshape Bottleneck-SG} \\
\includegraphics[width=0.325\columnwidth]{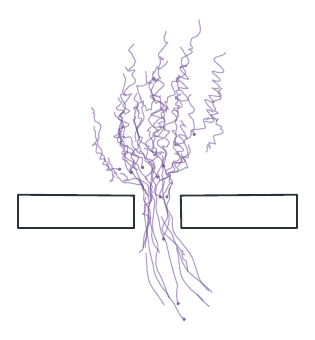} &
\includegraphics[width=0.325\columnwidth]{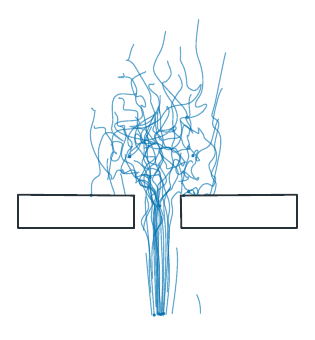} &
\includegraphics[width=0.325\columnwidth]{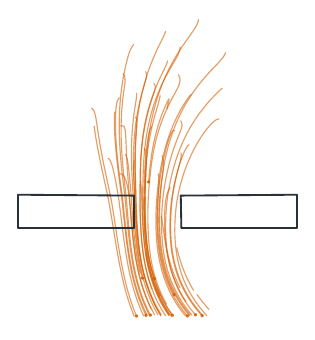}
\end{tabular}
\caption{Representative full-horizon trajectories for CrowdQueue and
Bottleneck-SG.}
\label{fig:qualitative-trajectories}
\end{figure}
\begin{figure}[t]
\centering
\includegraphics[width=\columnwidth]{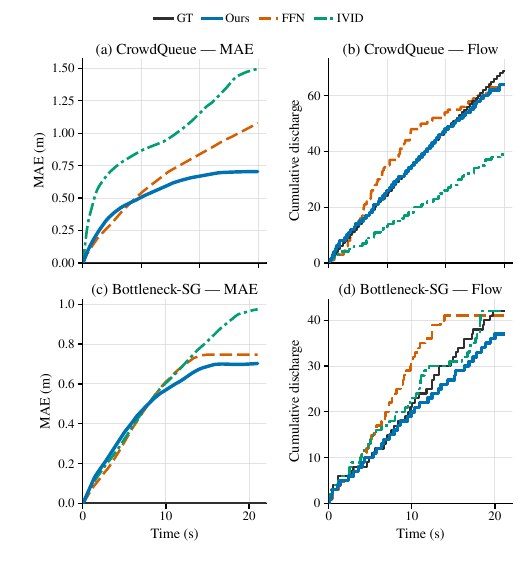}
\caption{MAE (left) and cumulative net-flow (right) on representative
CrowdQueue and Bottleneck-SG runs.}
\label{fig:running-mae-netflow}
\end{figure}
\begin{table*}[!t]
\centering
{%
\footnotesize
\setlength{\tabcolsep}{2.0pt}
\begin{tabular*}{\textwidth}{@{\extracolsep{\fill}}l*{15}{c}@{}}
\toprule
 & \multicolumn{3}{c}{W-1.2\,m} & \multicolumn{3}{c}{W-2.3\,m}
 & \multicolumn{3}{c}{W-3.4\,m} & \multicolumn{3}{c}{W-4.5\,m}
 & \multicolumn{3}{c}{\textbf{All widths}} \\
\cmidrule(lr){2-4}\cmidrule(lr){5-7}\cmidrule(lr){8-10}
\cmidrule(lr){11-13}\cmidrule(lr){14-16}
Method &
MAE\,$\downarrow$ & FCM\,$\downarrow$ & OT\,$\downarrow$ &
MAE\,$\downarrow$ & FCM\,$\downarrow$ & OT\,$\downarrow$ &
MAE\,$\downarrow$ & FCM\,$\downarrow$ & OT\,$\downarrow$ &
MAE\,$\downarrow$ & FCM\,$\downarrow$ & OT\,$\downarrow$ &
MAE\,$\downarrow$ & FCM\,$\downarrow$ & OT\,$\downarrow$ \\
\midrule
SFM
& \underline{1.132} & 20.190 & \underline{2.301}
& 0.801 & 6.638 & 1.059
& 1.356 & 23.654 & \underline{1.011}
& 1.334 & 16.426 & 1.572
& 1.231 & 19.148 & \underline{1.546} \\
GCVM
& 1.248 & 19.265 & 4.021
& 0.654 & 5.145 & 0.989
& 1.222 & 16.854 & 1.470
& 0.869 & 15.500 & 1.164
& \underline{1.085} & 16.124 & 2.107 \\
GCFM
& 2.024 & 16.172 & 11.592
& 0.740 & 4.590 & 1.791
& 0.855 & 19.970 & 2.659
& \underline{0.802} & 13.305 & 1.752
& 1.179 & 15.664 & 5.010 \\
IVID
& 4.159 & 16.953 & 72.358
& 1.482 & 5.879 & 5.498
& 1.388 & 22.751 & 2.865
& 1.045 & 12.616 & 1.719
& 2.135 & 16.807 & 23.566 \\
FusionForceNet
& 2.682 & \underline{8.470} & 38.064
& \underline{0.581} & \underline{2.433} & \underline{0.691}
& \textbf{0.669} & \textbf{2.388} & 2.013
& 0.802 & \underline{7.143} & \underline{0.898}
& 1.225 & \underline{5.143} & 11.205 \\
\midrule
\textbf{\ours{}}
& \textbf{0.507} & \textbf{2.177} & \textbf{0.432}
& \textbf{0.466} & \textbf{2.148} & \textbf{0.486}
& \underline{0.761} & \underline{3.364} & \textbf{0.669}
& \textbf{0.584} & \textbf{1.549} & \textbf{0.379}
& \textbf{0.597} & \textbf{2.397} & \textbf{0.504} \\
\bottomrule
\end{tabular*}
}
\caption{Zero-shot transfer to four unseen corridor widths.
The \textbf{All widths} column reports each model's mean score weighted by the number of evaluation steps per width.
\textbf{Bold} marks the best and
\underline{underline} the second-best value.
}
\label{tab:zeroshot}
\end{table*}

\ours{} is the smallest learned model in the comparison, with $0.08$\,M
trainable parameters.
\ours{} improves MAE by $5.3$--$25.3\%$ and FCM by $5.9$--$80.0\%$ over the strongest baseline for each dataset and metric.

Figure~\ref{fig:qualitative-trajectories} shows representative CrowdQueue and
Bottleneck-SG trajectories.
Across both representative runs in Figure~\ref{fig:running-mae-netflow},
\ours{} attains the lowest terminal MAE and most closely tracks the
observed cumulative net-flow, consistent with its low FCM.

\subsection{Zero-Shot Corridor Width Transfer}
\label{sec:exp_zeroshot}

CrowdQueue additionally provides four corridor widths (1.2, 2.3, 3.4, and
4.5\,m) that never enter training.
We selected five baselines based on their CrowdQueue performance in Table~\ref{tab:baselines}.
Table~\ref{tab:zeroshot} evaluates these baselines and \ours{} on the unseen
widths; learned-model weights and analytic-model calibrations remain unchanged
from CrowdQueue.
In the \emph{All widths} column, \ours{} achieves the lowest MAE and FCM,
$45.0\%$ and $53.4\%$ below the respective best baseline scores.

\subsection{Ablation Study}
\label{sec:exp_ablations}
\begin{table}[t]
\centering
{%
\footnotesize
\setlength{\tabcolsep}{3.5pt}
\begin{tabular}{@{}llcc@{}}
\toprule
Type & Variant & MAE$\downarrow$ & FCM$\downarrow$ \\
\midrule
\multicolumn{2}{l}{\textbf{\ours{}}} & \textbf{0.704} & \textbf{1.097} \\
\midrule
\multirow{2}{*}{\shortstack[l]{Learned\\component}}
 & w/o learned EOS (analytic Tait) & 0.822 & 1.587 \\
 & w/o learned density & 0.843 & 2.092 \\
\midrule
Context trunk & Separate encoders & 0.724 & 1.995 \\
\bottomrule
\end{tabular}
}
\caption{\ours{} component ablation on CrowdQueue.}
\label{tab:ablation}
\end{table}
\begin{table}[t]
\centering
{%
\footnotesize
\setlength{\tabcolsep}{3.5pt}
\begin{tabular}{llcc}
\toprule
Type & Variant & MAE$\downarrow$ & FCM$\downarrow$ \\
\midrule
\multicolumn{2}{l}{\textbf{\ours{}}} & \textbf{0.704} & \textbf{1.097} \\
\midrule
\multirow{4}{*}{\shortstack[l]{Constitutive\\form}}
 & Fully analytic WCSPH & 0.908 & 6.649 \\
 & Symmetric pressure operator & 1.424 & 8.909 \\
 & Symmetric EOS & 0.774 & 2.017 \\
 & Compressible SPH & 0.918 & 8.152 \\
\midrule
\multirow{2}{*}{\shortstack[l]{Physical\\scaffold}}
 & Learned interaction force & 0.790 & 20.104 \\
 & Black-box acceleration & 0.834 & 25.695 \\
\bottomrule
\end{tabular}
}
\caption{Physical-architecture ablation on CrowdQueue; the \ours{} row is
quoted from Table~\ref{tab:ablation}.
}
\label{tab:physical}
\end{table}

We conduct two complementary ablations on CrowdQueue.
Table~\ref{tab:ablation} evaluates the contributions of the learned density estimator, the learned equation of state, and the shared encoder.
Table~\ref{tab:physical} compares alternative constitutive forms and physical scaffolds.

First, the full configuration achieves the lowest MAE and FCM in
Table~\ref{tab:ablation}.
Relative to \ours{}, FCM increases by $44.7\%$ with the analytic Tait EOS and
by $90.7\%$ without learned density.
Separate encoders increase MAE by $2.8\%$ and FCM by $81.9\%$, supporting the
shared encoder.

Second, \ours{} achieves the lowest MAE and FCM across the
physical-architecture variants in Table~\ref{tab:physical}.
Among the constitutive-form variants, the fully analytic model, the symmetric
EOS, and the compressible variant without the rest-density anchor all degrade
both metrics relative to \ours{}; the fully analytic model raises FCM to
$6.1$ times that of \ours{}.
The \emph{learned interaction force} and \emph{black-box acceleration}
variants achieve lower MAE than \emph{fully analytic WCSPH}, while their FCM
values are $3.0$ and $3.9$ times as large, respectively.

Under trajectory supervision, directly learned force or acceleration models
can fit trajectories with limited physical guidance, yet leave collective
discharge weakly constrained.
The WCSPH density--pressure--force pathway preserves trajectory accuracy while reducing net-flow error (Table~\ref{tab:physical}).
\section{Conclusion}
\label{sec:conclusion}

We presented \ours{}, a learnable weakly compressible SPH model that learns density and the equation of state from real per-agent trajectories within a fixed force structure.
It attains state-of-the-art trajectory accuracy and net-flow validity on all three datasets and ranks first overall in zero-shot transfer to unseen corridor widths.
Ablations identify weakly compressible SPH as the most effective scaffold among the architectures compared. Models without this physical scaffold have much larger net-flow errors.
Weakly compressible SPH thus offers a physical foundation for data-driven models of collective motion in dense crowds.

\section*{Acknowledgments}
This work was supported by the National Research Foundation of Korea (NRF) grant funded by the Korea government (MSIT) (RS-2025-02223612).

\bibliography{references}

\clearpage
\appendix
\setcounter{table}{0}
\renewcommand{\thetable}{S\arabic{table}}
\setcounter{equation}{0}
\renewcommand{\theequation}{S\arabic{equation}}
\twocolumn[{\centering\Large\bfseries Supplementary Material\par\medskip}]

\section{Method Details}
\label{app:method}

This section collects the complete analytic forms and derivations deferred
from the method part of the main paper: the two fixed analytic forces, the
pressure closure, and the kernel construction, in turn.
Throughout, $(\cdot)_+$ denotes the positive part, $(x)_+=\max(x,0)$.

\begin{table*}[!t]
\centering
{%
\small
\setlength{\tabcolsep}{4pt}
\begin{tabular}{@{}lr@{\hspace{2.2em}}lr@{}}
\toprule
Parameter & Value & Parameter & Value \\
\midrule
\multicolumn{2}{@{}l}{\emph{Model and discretization}} &
\multicolumn{2}{@{}l}{\emph{Constitutive constants}} \\
Trainable parameters & 83{,}901 & Rest density $\rho_0$ & 4 \\
Neighbors $K$ & 8 & Stiffness $c$ & 2.25 \\
History frames $H$ & 8 & Exponent $\gamma$ & 2 \\
Smoothing length $h$ & 0.62\,m & Density-correction bound $\rho_{\mathrm{cap}}$ & 0.45 \\
Particle mass $m$ & 0.33 & Log-slope bound $s_{\mathrm{cap}}$ & 3 \\
Pressure-update interval $\kappa$ & 4 & Compressive cap $P_+$ & 80 \\
Simulator step $\Delta t$ & 0.02\,s & UMNN context size & 96 \\
Edge MLP widths & $6{\to}32{\to}32$ & UMNN hidden width & 25 \\
Node MLP width & 96 & UMNN quadrature & 16-pt Gauss--Legendre \\
LSTM hidden size & 96 & UMNN density interval & $[0.30,\,12.00]$ \\
\addlinespace
\multicolumn{2}{@{}l}{\emph{Numerical guards}} &
\multicolumn{2}{@{}l}{\emph{Goal-driving and wall forces}} \\
Density floor & 0.30 & Relaxation time $\tau$ & 0.36\,s \\
Pressure-force norm cap & 25 & Jam density $\rho_{\mathrm{jam}}$ & 6.53 \\
\addlinespace
\multicolumn{2}{@{}l}{\emph{Optimization}} & Speed floor $\eta_{\min}$ & 0.41 \\
Optimizer & AdamW & Wall range $d_0$ & 0.24\,m \\
Weight decay & $10^{-5}$ & Repulsion strength $k_{\mathrm{rep}}$ & 1.03 \\
Gradient-norm clip & 5.0 & Desired-speed calibration & 1.24 \\
Warm-up updates & 40 & Density-estimate neighbors $k$ & 6 \\
Learning rate & $6{\times}10^{-4}$ & Density clip range & $[0,\,18]$ \\
Entropy floor $\bar S_{\min}$ & 1.35 & & \\
Entropy weight $\lambda_{\mathrm{ent}}$ & $10^{-3}$ & & \\
\bottomrule
\end{tabular}
}
\caption{Shared hyperparameters of \ours{}, grouped by category. Values are rounded for display.}
\label{tab:supp-hparams}
\end{table*}

\paragraph{Goal-driving force.}
The fixed goal-driving force relaxes each pedestrian toward a density-reduced
desired velocity,
\begin{equation*}
\begin{aligned}
\mathbf{F}^{\mathrm{dest}}_i&=
\frac{v_{0,i}\,\eta_i\,\hat{\mathbf{e}}_i-\mathbf{v}_i^{t}}{\tau},\\
\eta_i&=\operatorname{clamp}\!\left(1-\tilde{\rho}_i/\rho_{\mathrm{jam}},
\eta_{\min},1\right),
\end{aligned}
\end{equation*}
where $\hat{\mathbf{e}}_i$ is the unit direction from $\mathbf{x}_i^t$ to
$\mathbf{g}$, $\tau$ is the relaxation time, $v_{0,i}$ is the free desired
speed of pedestrian $i$, and $\eta_i$ is the speed--density factor computed
from the $k$-nearest-neighbor density estimate $\tilde{\rho}_i$, jam density
$\rho_{\mathrm{jam}}$, and speed floor $\eta_{\min}$.
We estimate $v_{0,i}$ from pedestrian $i$'s historical trajectory data.
For the main comparisons, we take the 85th percentile of all valid speeds
recorded for that pedestrian across the run, using the scene default for 15 or fewer samples.
We clip the estimate to $[0.3,1.4]$\,m/s and multiply it by the
calibration factor in Table~\ref{tab:supp-hparams}.

\paragraph{Wall force.}
The fixed wall force is a soft linear repulsion active within range $d_0$,
\begin{equation*}
\mathbf{F}^{\mathrm{wall}}_i=
\sum_{w\in\mathcal{E}} k_{\mathrm{rep}}\,
\frac{\max\!\left(0,\,d_0-d_{iw}\right)}{d_0}\,
\hat{\mathbf{n}}_{iw},
\end{equation*}
where $\mathcal{E}$ is the set of wall segments, $d_{iw}$ is the distance from pedestrian $i$ to wall segment $w$,
$\hat{\mathbf{n}}_{iw}$ is the unit direction away from it, and
$k_{\mathrm{rep}}$ is the repulsion strength.

\paragraph{Weakly compressible closure.}
A pressure force requires a pressure field.
Pressure-projection methods solve a global pressure system to enforce
incompressibility.
Weakly compressible SPH (WCSPH) instead lets the kernel density estimate
deviate from a rest density $\rho_0$ and converts the deviation into pressure
through a stiff barotropic equation of state, the Tait model
\begin{equation*}
p_T(\rho)=\frac{c^2\rho_0}{\gamma}
\left[\left(\frac{\rho}{\rho_0}\right)^{\gamma}-1\right].
\end{equation*}
Because $p_T(\rho_0)=0$ and $p_T$ is increasing, a compressed neighborhood
($\rho_i>\rho_0$) receives positive pressure and is pushed apart, while an
expanded one ($\rho_i<\rho_0$) receives negative pressure and is drawn back
toward $\rho_0$.
The stiffness $c$ sets how strongly deviations are penalized, so the density
stays close to $\rho_0$ and the medium is only \emph{weakly} compressible.

\paragraph{Symmetric pressure operator.}
The continuum pressure acceleration is $-\nabla P/\rho$, and standard WCSPH
discretizes it with a symmetrized pairwise coefficient,
\begin{equation}
\mathbf{F}^{P}_i =
-\sum_{j\in\mathcal{N}_i}
\frac{m\,(P_i+P_j)}{\rho_i\rho_j}\,
\nabla_i W(q_{ij}),
\label{eq:app-sph-force}
\end{equation}
where $\mathcal{N}_i$ contains all pedestrians other than $i$ within radius $h$ of $i$, $m$ is the particle mass, and
$q_{ij}=r_{ij}/h$ is the pair distance normalized by the smoothing length $h$.
The coefficient $m(P_i+P_j)/(\rho_i\rho_j)$ is symmetric: it is unchanged
when $i$ and $j$ are swapped.

\paragraph{Crowd-level asymmetry.}
In a crowd, compression and attraction are not symmetric: bodies cannot be
compressed far, so crowding must produce strong repulsion, whereas open
space attracts only weakly.
\ours{} therefore departs from the classical closure on both sides: its
equation of state caps tension at $\beta P_+$, below the compressive
cap $P_+$, and its pressure force replaces the symmetric numerator
$P_i+P_j$ in Eq.~\eqref{eq:app-sph-force} with the signed combination
$P_j+\sigma_iP_i$ of the main paper, using the sign switch of \citet{sun2018tic}, also used by \citet{antuono2021les}, with $\sigma_iP_i=|P_i|$.
This switch suppresses attraction under uniform negative pressure and allows two pedestrians to respond unequally to each other.
The shared kernel is symmetric, but the signed pressure force need not conserve pair momentum because pressure models each pedestrian's local response.

\paragraph{Kernel bases and normalization.}
The learned kernel $W^{\theta}$ of the main paper is a
softmax mixture over six fixed
radial bases: the two-dimensional Wendland $C^4$ kernel and a family of
five power profiles,
\begin{equation}
\begin{aligned}
\phi_0(q)&\propto(1-q)_+^6\left(1+6q+\tfrac{35}{3}q^2\right),\\
\phi_{a-1}(q)&\propto(1-q)_+^a,\qquad a\in\{2,\dots,6\}.
\end{aligned}
\label{eq:app-bases}
\end{equation}
The Wendland kernel is the standard smooth choice of modern SPH; the power
family peaks progressively more sharply at contact as $a$ grows.
For example, its $a{=}3$ member matches the radial profile of the classical spiky kernel of
interactive SPH, whose radial derivative remains nonzero as $q\to0^+$,
whereas that of the Wendland kernel vanishes.
Mixing the six therefore lets the learned weights move the density response
between a smooth standard kernel and an increasingly contact-peaked one.
The prefactors of the five power bases are not tuned; they are forced by
unit integration in two dimensions. With $r=qh$ and
$\mathrm{d}A=2\pi r\,\mathrm{d}r$,
\begin{equation*}
\int \phi_{a-1}\,\mathrm{d}A
= C_a\!\int_0^1 (1-q)^a\,2\pi q\,h^2\,\mathrm{d}q
= \frac{2\pi h^2 C_a}{(a+1)(a+2)},
\end{equation*}
using $\int_0^1 q(1-q)^a\,\mathrm{d}q=B(2,a+1)=1/[(a+1)(a+2)]$. Setting the
integral to one gives $C_a=(a+1)(a+2)/(2\pi h^2)$, the coefficient used in
the main paper. The Wendland basis $\phi_0$ is likewise unit-normalized.
Because the four kernel conditions stated in the main paper (nonnegativity,
radial decrease, compact support, and unit normalization) are each preserved
under convex combination, the softmax constraint on the mixture weights is
sufficient for $W^{\theta}$ to remain a valid SPH kernel.

\paragraph{Pair symmetrization.}
The learned kernel is per-pedestrian: the mixture weights
$\boldsymbol{\mu}_i$, and with them the kernel $W_i$, come from pedestrian
$i$'s own encoding, whereas the density estimate and the pressure force are
pairwise quantities evaluated with one shared kernel per pair.
Because the mixture is linear in the bases, averaging the mixture weights is
identical to averaging the two per-pedestrian kernels,
\begin{equation*}
\sum_{b}\mu_{ij,b}\,\phi_b
=\sum_{b}\tfrac12(\mu_{i,b}+\mu_{j,b})\,\phi_b
=\tfrac12\left(W_i+W_j\right),
\end{equation*}
where $b$ indexes the six bases of Eq.~\eqref{eq:app-bases}; this is the same
form used classically to symmetrize SPH kernels with variable smoothing
lengths.

\section{Implementation Details}
\label{app:impl}

Table~\ref{tab:supp-hparams} lists the settings shared across the three datasets.
\begin{table*}[!t]
\centering
{
\small
\setlength{\tabcolsep}{5pt}
\begin{tabular}{@{}p{0.25\textwidth}p{0.69\textwidth}@{}}
\toprule
Variant & Intervention \\
\midrule
w/o learned EOS &
Bounded analytic Tait EOS with learned density and the shared encoder retained \\
w/o learned density &
Fixed Wendland kernel with the bounded density correction disabled \\
Separate encoders &
Independent, parameter-matched encoders for the kernel, density correction, and EOS \\
\midrule
Fully analytic WCSPH &
Learned density and the equation of state disabled within the WCSPH factorisation \\
Symmetric pressure operator &
Standard symmetric SPH pressure operator in an analytic WCSPH model \\
Symmetric EOS &
Tensile ratio fixed to $\beta=1$ \\
Compressible SPH &
Equation of state without the rest-density anchor \\
Learned interaction force &
Interaction force predicted directly without the WCSPH factorisation \\
Black-box acceleration &
Total acceleration predicted directly without force decomposition \\
\bottomrule
\end{tabular}
}
\caption{Definitions of the ablation variants.}
\label{tab:ablation-variants}
\end{table*}

\begin{table*}[!t]
\centering
{%
\small
\setlength{\tabcolsep}{4pt}
\begin{tabular}{@{}lccc@{}}
\toprule
Method & MAE\,$\downarrow$ & FCM\,$\downarrow$ & OT\,$\downarrow$ \\
\midrule
\multicolumn{4}{@{}l}{\emph{CrowdQueue}} \\
IVID             & $1.51 \pm 0.22$   & $16.20 \pm 2.90$  & $18.60 \pm 2.80$ \\
FusionForceNet   & $1.09 \pm 0.13$   & $5.52 \pm 0.50$ & $18.90 \pm 1.90$ \\
\textbf{\ours{}} & $0.71 \pm 0.03$ & $1.10 \pm 0.09$ & $0.53 \pm 0.03$ \\
\midrule
\multicolumn{4}{@{}l}{\emph{Bottleneck-SG}} \\
IVID             & $0.98 \pm 0.13$ & $2.75 \pm 0.49$ & $2.12 \pm 0.32$ \\
FusionForceNet   & $0.75 \pm 0.09$ & $5.47 \pm 0.34$ & $2.32 \pm 0.23$ \\
\textbf{\ours{}} & $0.71 \pm 0.03$ & $2.58 \pm 0.21$ & $0.47 \pm 0.03$ \\
\midrule
\multicolumn{4}{@{}l}{\emph{Narrow-door}} \\
IVID             & $1.57 \pm 0.23$   & $38.60 \pm 6.90$  & $4.56 \pm 0.68$ \\
FusionForceNet   & $0.78 \pm 0.12$   & $8.27 \pm 0.70$ & $1.62 \pm 0.16$ \\
\textbf{\ours{}} & $0.69 \pm 0.03$ & $4.97 \pm 0.40$ & $0.74 \pm 0.04$ \\
\bottomrule
\end{tabular}
}
\caption{Mean $\pm$ standard deviation over three training runs with
different random seeds.}
\label{tab:seed-variability}
\end{table*}

\paragraph{Encoder inputs.}
The encoder initializes the $H$ history slots with copies of the first frame.
The ten active node features are velocity and its magnitude, destination direction and
distance, gate distance, and nearest-wall distance and normal.
Two additional input channels are set to zero after normalization.
The edge vector holds relative position, distance, relative velocity, and a
validity indicator that marks empty neighbor slots, so that the encoder
averages over filled slots only.

\paragraph{Constitutive constants.}
The tensile ratio $\beta$ is the one constitutive constant chosen per dataset ($0.10$ for
CrowdQueue, $0.50$ for Bottleneck-SG, and $0.10$ for Narrow-door).
Outside the density interval of Table~\ref{tab:supp-hparams}, the learned equation of state is continued
with the corresponding boundary slope.

\paragraph{Initialization.}
The Wendland logit is initialized 12 above the other five logits, giving
the Wendland basis an initial weight of $1/(1+5e^{-12})$.
The density-correction head and the final layer of the log-slope network are
zero-initialized, so $\rho_i=\rho_i^K$ and $\omega_\theta=1$ before training.

\paragraph{Rollout safeguards.}
\ours{} and its ablations limit acceleration, speed and per-step displacement. A proposed wall crossing restores the previous position and updates velocity from the accepted displacement.
The baseline comparisons use each baseline's original rollout. On CrowdQueue, rollback affected 3,770 of 86,393 active pedestrian-steps (4.36\%). Among these steps, the mean and maximum position corrections were 0.29 and 12.70\,mm.

\paragraph{Baseline reproduction.}
We reproduce the baselines following their published methods, using official
implementations where available.
GCVM and IVID, whose official code is unavailable, are partial
reproductions implemented faithfully from their original papers.

\paragraph{Validation and test runs.}
The train/validation/test run counts are 2/1/1 for CrowdQueue, 4/1/1 for Bottleneck-SG, and 20/4/8 for Narrow-door. We select checkpoints by the lowest validation MAE and report test results for the main comparison and both ablations.

\paragraph{Ablation variants.}
Table~\ref{tab:ablation-variants} specifies the interventions represented by
the ablation variants of the main paper.

\paragraph{Computing infrastructure.}
All training and evaluation ran on a single machine with one NVIDIA GeForce
RTX 5090 GPU with 32\,GB of memory, an Intel Xeon E5-2682 v4 CPU, and
128\,GB of system memory, running Ubuntu 20.04, using Python 3.10, PyTorch
2.7.1 built for CUDA 12.8, and NumPy 2.2.6.

\paragraph{Random seeds and number of runs.}
All sources of pseudo-randomness are controlled through explicit seeds for
Python, NumPy, and PyTorch on both CPU and CUDA.
The main paper reports results for learned models trained with seed 0.
To quantify run-to-run variability, \ours{} and the two strongest learned
baselines, IVID and FusionForceNet, are additionally retrained on every
dataset with three different random seeds;
the mean and sample standard deviation of each metric over these three runs
are reported in Table~\ref{tab:seed-variability}.
\paragraph{Hyperparameter search.}
During development, the model-internal hyperparameters were explored under
the checkpoint-selection rule of the main paper: the encoder capacity
over paired small and large variants of five architecture families; the
density-correction bound $\rho_{\mathrm{cap}}$ over values within
$[0.35,\,0.90]$; the tensile ratio $\beta$ over a small per-dataset grid
within $[0.10,\,0.50]$; and the kernel-entropy weight
$\lambda_{\mathrm{ent}}$.

\section{Usage of LLMs}
\label{app:llm-usage}

All aspects of this work, including the conceptualization, methodology,
experiments, and analysis, were independently carried out by the authors. The
final manuscript was refined with the assistance of a large language model for
language polishing to improve clarity and coherence. However, the intellectual
content and scientific contributions remain solely the work of the authors.
\end{document}